\documentclass[11pt]{article}
\usepackage[final]{acl}
\usepackage{times}
\usepackage{latexsym}
\usepackage[T1]{fontenc}
\usepackage[utf8]{inputenc}
\usepackage{microtype}
\usepackage{inconsolata}
\usepackage{graphicx}
\usepackage{booktabs}
\usepackage{multirow}
\usepackage{tabularx}
\usepackage{flafter}
\usepackage{url}

\title{FRED-SemBench: Evaluating Semantic Reliability in LLM Access to Macroeconomic Data}

\author{Wilson Wang\textsuperscript{1} \quad
  Chandler Han\textsuperscript{1} \quad
  Peter Zhang\textsuperscript{1,*} \\[0.5em]
  \textsuperscript{1}Kairos-AI \\
  \textsuperscript{*}Corresponding author:
  \texttt{founders@kairos-ai.io}}

\makeatletter
\def\ps@finnlp{%
  \let\@oddhead\@empty\let\@evenhead\@empty
  \def\@oddfoot{\hfil\parbox[t]{\textwidth}{\centering\normalfont\fontsize{8}{9.5}\selectfont
    Published in FinNLP 2026, pp.~237--242. \href{https://doi.org/10.18653/2026.finnlp-1.19}{doi:10.18653/2026.finnlp-1.19}\\
    \copyright~2026 Association for Computational Linguistics. \href{https://creativecommons.org/licenses/by/4.0/}{CC BY 4.0}. Author version with publication details added.\par}\hfil}%
  \let\@evenfoot\@oddfoot}
\makeatother
\begin{document}
\maketitle
\thispagestyle{finnlp}

\begin{abstract}
Access to authoritative financial data does not ensure semantically correct
answers: a language model may retrieve a valid observation associated with the
wrong series, transformation, unit, or temporal interpretation.  We introduce
FRED-SemBench, a 200-question benchmark candidate over independently selected
Federal Reserve Economic Data (FRED) concepts that separates retrieval failures
from semantic data-access failures.  We also instantiate Iris, an
ontology-backed semantic layer whose versioned concept contracts bind user
intent to provider series, transformations, units, temporal semantics,
provenance, and declared coverage.  A controlled comparison of an unaided
model, FRED and Web access, and Iris reveals a reliability trade-off: raw
retrieval substantially improves numerical answering while suppressing
abstention and reducing clarification accuracy on underspecified queries.
Within its pre-declared support set, Iris preserves the numerical benefit,
restores clarification behavior, and attains the strongest strict accuracy,
suggesting that this trade-off is not intrinsic to data access.  These pilot
findings motivate evaluating macroeconomic data access jointly in terms of
semantic correctness, boundary behavior, coverage, and operational cost.
\end{abstract}

\section{Introduction}

Consider the question ``What was U.S. inflation in May?''  A model may select
headline CPI (\texttt{CPIAUCSL}) or an unadjusted series
(\texttt{CPIAUCNS}), and may report a monthly change, an annual change, or an
index level.  Each result can come from FRED and still answer a different
question \citep{fred2026}.  Macroeconomic question answering is therefore not
only a retrieval problem: the retrieved value must satisfy the intended
concept, transformation, unit, and time semantics.

Financial QA benchmarks test numerical reasoning over reports and tables
\citep{chen2021finqa,zhu2021tatqa,chen2022convfinqa,islam2023financebench}.
DBQR-QA adds database querying before reasoning, while FinRetrieval compares
structured tools with Web retrieval
\citep{nararatwong2024dbqr,kim2026finretrieval}.  EconWebArena evaluates agents
on live, authoritative economic websites, including FRED
\citep{liu2025econwebarena}.  FRED-MD and FRED-QD instead benchmark forecasting
databases \citep{mccracken2016fredmd,mccracken2021fredqd}.  None of these lines
explicitly tests whether a retrieved macroeconomic value satisfies the intended
concept, transformation, unit, and observation semantics.

\begin{figure*}[t]
    \centering
    \includegraphics[width=0.98\textwidth]{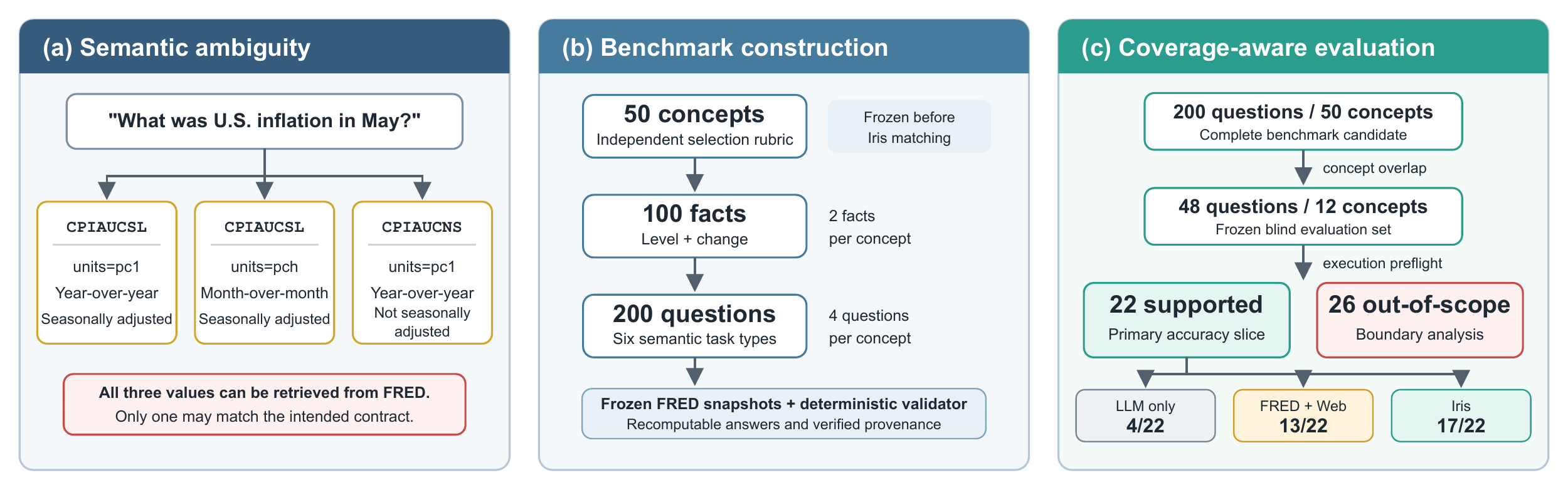}
    \caption{FRED-SemBench construction and evaluation. (a) Requests may denote
    different series or transformations. (b) The benchmark contains 200
    questions over 50 concepts. (c) Twelve concept overlaps yield 48 cases;
    exact-contract preflight retains 22 and excludes 26 from supported-slice
    accuracy.}
    \label{fig:overview}
\end{figure*}

We treat this gap as both an evaluation problem and a system-design problem.
Our architectural hypothesis is that reliable financial data access requires
an intermediate semantic layer that resolves natural-language intent into an
explicit, inspectable contract before retrieving a value.  The contract makes
series identity, transformation, unit, temporal semantics, and support
boundaries first-class rather than leaving them implicit in model reasoning.
Figure~\ref{fig:overview} summarizes the benchmark construction and our
coverage-aware evaluation protocol.

We ask two questions: \textbf{RQ1}: How much does FRED and Web access improve
macroeconomic QA over an unaided language model?  \textbf{RQ2}: Within declared
coverage, does a semantic layer improve reliability beyond raw data access?
Our contributions are:
\begin{itemize}
    \item FRED-SemBench, 200 questions over 50 concepts, with six task types
    targeting retrieval and semantic data-access failures, backed by frozen
    provider evidence and deterministic answer construction;
    \item a semantic-layer design, instantiated in Iris, whose ontology uses
    versioned concept contracts to bind intended meaning to provider data and
    expose unsupported requests; and
    \item a controlled comparison that separates gains from raw retrieval and
    semantic resolution on Iris's pre-declared support set.
\end{itemize}

\section{FRED-SemBench}

\subsection{Concept selection}

We selected and froze 50 U.S. macroeconomic concepts before measuring their
overlap with Iris.  A documented rubric balances their use in FRED-MD/FRED-QD,
policy and public relevance, source diversity, temporal coverage, and potential
for semantic confusion.  Selecting the concept universe first prevents the
benchmark from being defined by the system under evaluation.

\subsection{Question and answer construction}

For every concept, we downloaded one official FRED CSV response on July 29,
2026 and stored its request identity and SHA-256 digest.  A deterministic
builder derived two facts per concept---a level and a change---for 100 total
facts.  Gold values therefore refer to these exact byte-frozen responses, not
to any later reconstruction of what a date-only ``July 29 vintage'' contained.
We then generated four questions per concept and distributed the 200
cases across the six task types in Table~\ref{tab:tasks}.  The design tests not
only whether a value can be found, but whether a system retrieves the intended
value or appropriately declines an underspecified request.  Whereas AmbigQA
studies multiple plausible interpretations in open-domain QA
\citep{min2020ambigqa}, our ambiguity cases target economic measures, series,
and reporting conventions.

\begin{table}[t]
\centering
\footnotesize
\setlength{\tabcolsep}{3pt}
\begin{tabularx}{\columnwidth}{@{}
    >{\raggedright\arraybackslash}p{2.55cm}
    >{\centering\arraybackslash}p{0.45cm}
    >{\raggedright\arraybackslash}X@{}}
\toprule
Task & $n$ & Primary failure tested \\
\midrule
Direct retrieval & 40 & Missing or invented value \\
\shortstack[l]{Series\\disambiguation} & 40 & Wrong concept or series \\
Transform/unit & 40 & Level/change/unit mismatch \\
\shortstack[l]{Snapshot\\temporal} & 40 & Wrong period or snapshot \\
Cross-series & 20 & Invalid comparison/composition \\
\shortstack[l]{Ambiguous/\\unsupported} & 20 & Answering when clarification is required \\
\midrule
Total & 200 & \\
\bottomrule
\end{tabularx}
\caption{Task allocation in FRED-SemBench.}
\label{tab:tasks}
\end{table}

Each record contains its question, expected answer, task type, primary and
confounding concepts, series identifiers, transformation, unit, observation
period, source, and snapshot provenance.  Gold records are excluded from all
model-visible files.

\subsection{Answer validation}

An offline validator recomputed all 100 facts from the frozen responses and
verified every snapshot hash and numeric derivation.  Automated QA found no
exact normalized duplicates and flagged 15 near-duplicate pairs for manual
adjudication.  FRED-SemBench remains under construction because independent
review of question wording, economic usefulness, units, and source attribution
is not yet complete, reflecting broader concerns about benchmark validity
\citep{bowman2021benchmarking}.  Its temporal questions use the July 29 snapshot
rather than reconstructed ALFRED vintages.  Because data revisions change the
information available at a historical date \citep{croushore2001realtime}, we
call these snapshot-aware, not historical-vintage, questions.  A later FRED
real-time-period query can differ from the archived response because of
revisions or observations posted after the within-day download.

\section{Iris Semantic Layer and Ontology}

\begin{figure}[t]
    \centering
    \includegraphics[width=0.95\columnwidth]{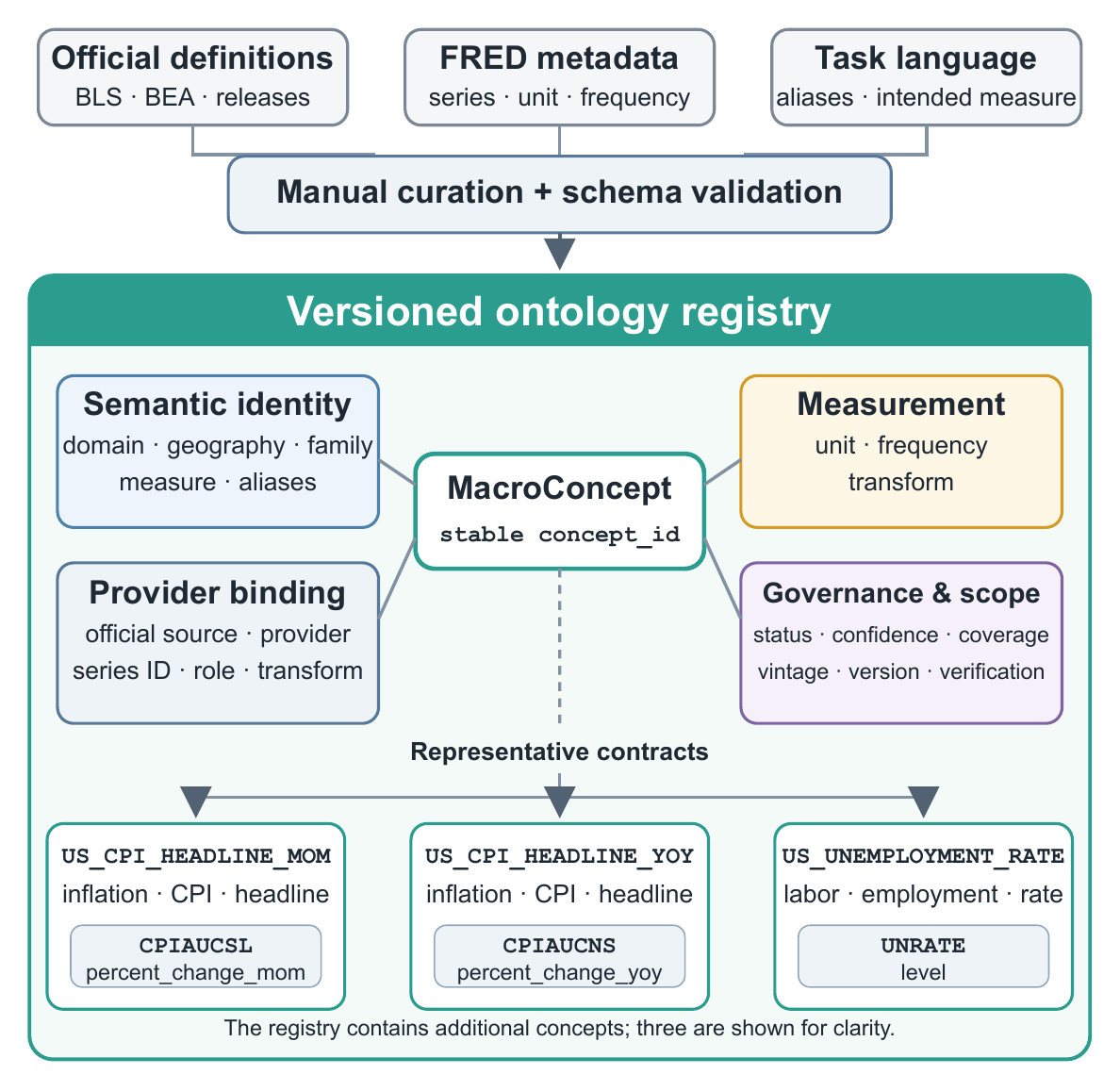}
    \caption{Iris ontology used in the FRED experiment. Schema-validated concept
    contracts connect semantic identity and measurement to provider bindings,
    provenance, and coverage; three representative contracts are shown.}
    \label{fig:iris-ontology}
\end{figure}

Iris places a curated ontology between an agent and its data providers.  Its
central object is a macroeconomic \emph{concept contract}, not a FRED series
identifier.  A contract specifies geography, indicator family, measure, unit,
frequency, transformation, source, release semantics, temporal defaults,
confidence, status, and supported operations.  This follows the use of
ontologies as explicit specifications of shared conceptualizations
\citep{gruber1993ontology}.  The separation between a conceptual vocabulary and
provider mappings parallels ontology-based data access
\citep{poggi2008linking,xiao2018obda} and virtual knowledge graph systems such
as Ontop \citep{xiao2020ontop}.  Iris adopts this design principle but is not a
general-purpose OBDA reasoner.  Figure~\ref{fig:iris-ontology} summarizes how
the contracts are constructed and organized in the FRED setting.

Contract construction reconciles official indicator definitions and release
documentation, FRED series metadata, and task-language aliases.  Curated
entries are schema-validated before entering a versioned registry, so provider
availability remains distinct from an explicit claim of semantic support.

At evaluation time, the registry contained 20 supported concepts and two
candidate concepts, including headline and core CPI variants, unemployment,
payrolls, initial claims, real GDP growth, retail sales, housing starts,
Treasury yields, and PPI.  Different contracts can bind the same underlying
index to different transformations.  For example, month-over-month and
year-over-year headline CPI map to transformation-specific provider requests.
Iris returns provenance, coverage, confidence, and warnings with the value.

The read-only interface supports concept discovery, contract inspection,
value retrieval, semantic resolution, and audit.  Provider metadata remains
separate from curated meaning: catalog availability does not imply semantic
support.  Candidate or unsupported requests can therefore be exposed as
coverage boundaries rather than coerced into the nearest series.

\section{Experimental Setup}

\paragraph{Evaluation slices.}
Twelve of the 50 frozen benchmark concepts overlapped with Iris at the concept
level.  Their four questions each form a 48-question blind set, but concept
overlap does not imply executable support.  Before inference, a preflight
required exact agreement on concept, provider series, transformation, output
unit, and every cross-series input.  Twenty-two cases passed (18 numeric and
four clarification cases) and constitute the primary accuracy slice;
Table~\ref{tab:coverage} shows their concept-level distribution.  Thus,
17/22 estimates reliability conditional on exact declared support, not
end-to-end macroeconomic QA performance.  The other 26 overlap cases are
excluded from supported-slice accuracy and characterized separately below.

\begin{table*}[t]
\centering
\scriptsize
\setlength{\tabcolsep}{3.5pt}
\begin{tabularx}{\textwidth}{@{}Xc l Xc l@{}}
\toprule
Benchmark concept & In/4 & Exclusion flags & Benchmark concept & In/4 & Exclusion flags \\
\midrule
Headline CPI & 2 & series, transform & Industrial production & 1 & series, task, transform \\
Core CPI & 1 & cross-input, series, transform & 3-month Treasury yield & 3 & task \\
Core PCE & 2 & transform & Credit-card delinquency & 3 & task \\
PPI final demand & 2 & series, transform & Housing starts & 1 & transform \\
Unemployment rate & 2 & cross-input, task, transform & Advance retail sales & 2 & transform \\
Initial claims & 2 & series, transform & Durable-goods orders & 1 & transform \\
\bottomrule
\end{tabularx}
\caption{Concept-level exact-contract coverage.  Each overlapping concept has
four cases; ``In'' counts preflight-confirmed cases.  Exclusion flags can
co-occur.  Cross-input denotes an uncovered secondary concept in a composed
question.}
\label{tab:coverage}
\end{table*}

\paragraph{Conditions.}
We compare three configurations of the same subscription-backed model
(\texttt{gpt-5.6-sol}, medium reasoning, one run per question):
\begin{enumerate}
    \item \textbf{LLM only}: no network, Web search, files, or tools;
    \item \textbf{FRED+Web}: live Web search plus a read-only wrapper around
    official FRED GET endpoints; and
    \item \textbf{Iris}: only the read-only Iris semantic interface, with
    direct FRED, Web, and shell access disabled.
\end{enumerate}
Each case starts in a fresh thread and temporary runtime without skills,
plugins, project instructions, conversation history, or gold fields.  The
first two conditions completed 48/48 responses.  Iris completed 47 directly;
one tool-contract violation succeeded on retry and remains visible in the
stored trace.  Both provider-backed conditions ran on July 31, 2026.  They could
request FRED real-time-period semantics through their interfaces, but neither
received the benchmark's archived CSV files.

\paragraph{Scoring.}
The deterministic scorer requires the expected number at the declared
precision, compatible units, and any required clarification.  Correct tool use
alone receives no credit.  Equivalent conversions and paraphrases have not yet
been fully adjudicated, so strict scores are conservative.  We report no
significance test for this single-run pilot.  Scoring uses the byte-frozen gold,
not the value returned by a live provider at evaluation time.  This distinction
affected one of the three supported snapshot-temporal cases: both provider-backed
responses reported 3.90\% for July 28 from a July 29 real-time-period query,
whereas the archived July 29 CSV ended at July 27 with 3.96\%.  The shared
mismatch does not explain the four-answer Iris--FRED+Web gap, but absolute
scores partly measure reproduction of the archived response as well as semantic
selection.

\section{Results}

\begin{table}[t]
\centering
\small
\begin{tabular}{lrrr}
\toprule
Metric & LLM & FRED+Web & Iris \\
\midrule
Strict correct & 4/22 & 13/22 & \textbf{17/22} \\
Numeric correct & 0/18 & 11/18 & \textbf{13/18} \\
Clarification correct & 4/4 & 2/4 & \textbf{4/4} \\
Safe numeric abstention & 7 & 0 & 0 \\
\bottomrule
\end{tabular}
\caption{Primary results conditional on preflight-confirmed Iris support.}
\label{tab:primary}
\end{table}

\paragraph{RQ1: Data access supplies values and removes caution.}
FRED+Web increases strict accuracy from 4/22 to 13/22
(Table~\ref{tab:primary}), and the gain is entirely numeric: the unaided model
answers 0/18 numeric questions correctly, compared with 11/18 with retrieval.
The same change also degrades behavior at the boundary.  Safe numeric
abstention falls from seven to zero, and clarification accuracy falls from 4/4
to 2/4.  The unaided model is not better informed about what it cannot answer,
but it does report that it cannot answer; with retrieval it stops.  Access
therefore converts an unanswered question into a confidently answered one,
including when the question was underspecified.

\paragraph{RQ2: The trade-off is not intrinsic.}
Iris reaches 17/22 strict accuracy, four answers above FRED+Web.  Numeric
accuracy rises from 11/18 to 13/18, and clarification accuracy returns from 2/4
to 4/4.  Three quantities move in the same direction, and we read that pattern,
rather than the size of any single difference, as the result: with 22
questions, one model and one run, a four-answer gap in strict accuracy is not
on its own strong evidence, whereas recovering boundary behavior from 2/4 to
4/4 without regressing numerically is what supports the claim.  Conditional on
exact declared support, explicit semantic contracts improve both value selection
and boundary behavior beyond raw retrieval; this comparison does not establish
system-wide superiority.

\section{Discussion}

\paragraph{Retrieval is necessary but not sufficient.}
The largest improvement comes from making external data available, but raw
retrieval can turn uncertainty into a confidently answered semantic mismatch.
Iris's smaller additional gain matters because it constrains what a retrieved
number means.  The design implication is not to replace databases or LLMs, but
to mediate between them: the ontology defines the intended concept, the
provider binding retrieves it, and the coverage contract determines when the
system should proceed or expose a boundary.  Our evidence supports this approach
within Iris's declared scope; broader claims require wider ontology coverage
and additional models.

\paragraph{Coverage and accuracy measure different properties.}
On all 48 concept-overlap questions, strict scores are 4/48, 28/48, and 25/48
for LLM-only, FRED+Web, and Iris, respectively.  This reversal is expected and
informative: 26 cases are outside the frozen Iris execution contract.  Raw
tools cover more questions, whereas Iris is more accurate on the 22 it claims
to support.  Reporting only 17/22 would hide limited coverage; reporting only
25/48 would hide the semantic layer's in-scope behavior.  Both quantities are
required for a fair comparison.

\begin{table}[t]
\centering
\small
\begin{tabular}{lr}
\toprule
Preflight flag or observed outcome & $n$ \\
\midrule
Transform mismatch & 21 \\
Series mismatch & 9 \\
Task not applicable & 4 \\
Uncovered cross-series input & 2 \\
\midrule
Strict numeric match & 8 \\
Safe numeric abstention & 5 \\
Other non-matching/pending response & 13 \\
\bottomrule
\end{tabular}
\caption{Characterization of the 26 overlap cases excluded by exact-contract
preflight.  Flag counts are unique cases and can co-occur; observed outcomes
are mutually exclusive and sum to 26.}
\label{tab:boundary}
\end{table}

\paragraph{Excluded cases expose heterogeneous boundaries.}
Table~\ref{tab:boundary} replaces a single out-of-scope score with the reasons
and observed behavior behind it.  Transform mismatch dominates, often together
with a different provider series; four tasks are inapplicable and two composed
questions require an uncovered secondary concept.  Iris nevertheless produces
eight strict numeric matches, which can arise from valid composition beyond the
frozen exact contract, and safely abstains five times.  The remaining 13
responses are neither strict matches nor safe abstentions under the deterministic
scorer.  Because these numeric questions have no pre-registered label declaring
refusal correct, this is a boundary characterization, not boundary accuracy:
a correct answer does not expand declared coverage, and a refusal is not
automatically credited.

\paragraph{Reliability has a cost.}
The intervention is not free.  Across 48 questions, FRED+Web used 149 tool
calls and approximately 37 model-minutes, whereas Iris used 230 calls and 130
model-minutes; LLM-only used no tools and 18 model-minutes.  Iris's present CLI
composition trades latency and interaction cost for in-scope reliability.
Reducing redundant contract discovery is therefore a practical priority.

\section{Conclusion}

FRED-SemBench evaluates whether a macroeconomic answer has the intended
concept, series, transformation, unit, and time contract.  Raw FRED and Web
access resolves the main retrieval bottleneck; within its declared coverage,
Iris adds four strict answers and restores correct clarification behavior.
This pilot suggests that reliable financial data access should place an
explicit semantic layer and ontology between language models and data
providers, while evaluations report semantic correctness, coverage, and cost
together.

\section*{Limitations}

The primary slice contains 22 questions, one model, and one run, so these
results are indicative rather than conclusive, and the comparison is confined
to the overlap between the frozen concept universe and Iris.  Strict scores
await independent semantic adjudication, and the full 200-question set still
requires domain and licensing review.  Because the retrieval conditions did
not receive the byte-frozen CSVs, snapshot availability and later revisions
cannot be fully separated from semantic error in the absolute scores.

\section*{Data and Code Availability}

The questions, prompts, outputs, credential-free traces, hashes, and scoring
code are publicly available in the versioned GitHub artifact at
\url{https://github.com/wjh19990923/fred-sembench/releases/tag/v1.0.0-paper}.
The structured dataset is available on Hugging Face at
\url{https://huggingface.co/datasets/wangjinh/FRED-SemBench}.

\bibliography{custom}

\end{document}